\documentclass{article}
\usepackage{arxiv}

\usepackage[utf8]{inputenc}
\usepackage[T1]{fontenc}

\usepackage{amsmath,amsfonts,bm}

\def\eqref#1{equation~\ref{#1}}

\def\1{\bm{1}}

\DeclareMathAlphabet{\mathsfit}{\encodingdefault}{\sfdefault}{m}{sl}
\SetMathAlphabet{\mathsfit}{bold}{\encodingdefault}{\sfdefault}{bx}{n}

\usepackage{graphicx}
\usepackage{algorithm}
\usepackage{algpseudocode}
\usepackage{booktabs}
\usepackage{amssymb}
\usepackage{multirow}
\usepackage{threeparttable}
\usepackage{tabularx}
\usepackage{array}
\usepackage{caption}
\usepackage{float}
\usepackage{microtype}
\usepackage{natbib}
\usepackage{doi}
\usepackage{url}
\usepackage{xcolor}
\usepackage{hyperref}

\graphicspath{{figures/}}

\title{Nomi-Mem: Hippocampus--neocortex-inspired \\ Sparse--Dense Memory Self-Organization \\ for LLM Agents}
\author{
  {\normalfont Ziyi Shi$^{1}$ \quad Chenlu Wang$^{2}$ \quad Junjie Yang$^{1}$ \quad Xusen Guo$^{3}$ \quad Yuyan Li$^{3,4}$} \\
  {\normalfont Yusong Huang$^{3,4}$ \quad Xinhu Zheng$^{3}$ \quad Hongliang Lu$^{5}$ \quad Hai Yang$^{1}$} \\[0.5em]
  {\normalfont\footnotesize $^{1}$The Hong Kong University of Science and Technology \quad $^{2}$Shanghai Jiao Tong University} \\
  {\normalfont\footnotesize $^{3}$The Hong Kong University of Science and Technology (Guangzhou)}\quad $^{4}$ANU Intelligent\\
  {\normalfont\footnotesize $^{5}$Southern University of Science and Technology}
}
\date{}

\renewcommand{\shorttitle}{Nomi-Mem: Hippocampus--Neocortex-Inspired Sparse--Dense Memory Self-Organization}
\definecolor{NomiBlue}{RGB}{38,84,124}
\definecolor{NomiTeal}{RGB}{0,104,112}
\hypersetup{
  pdftitle={Nomi-Mem: Hippocampus--Neocortex-Inspired Sparse--Dense Memory Self-Organization for LLM Agents},
  pdfauthor={Ziyi Shi, Chenlu Wang, Junjie Yang, Xusen Guo, Yuyan Li, Yusong Huang, Xinhu Zheng, Hongliang Lu, Hai Yang},
  pdfsubject={Long-term memory retrieval for LLM agents},
  pdfkeywords={LLM agents, long-term memory, retrieval-augmented generation, memory self-organization},
  colorlinks=true,
  linkcolor=NomiBlue,
  citecolor=NomiBlue,
  urlcolor=NomiTeal
}

\begin{document}
\maketitle
\vspace{-1em}
\begin{abstract}
Memory is essential for LLM agents to retain and reuse information,
but reliable associative access remains challenging over extended interactions.
Relevant evidence may span temporally distant interactions, yet existing methods often decouple
associative memory organization from fine-grained evidence retrieval and therefore miss related information.
Inspired by hippocampus--neocortex interactions in human
memory, we propose \textsc{Nomi-Mem}, a sparse--dense memory self-organization framework for LLM agents.
Within the resulting memory bank, Sparse Attractor (SA) performs associative indexing over topic basins, while Dense Representation (DR) supports fine-grained memory consolidation over candidate chunks.
Sparse-to-dense activation and dense-to-sparse calibration close the bidirectional interaction loop, forming a brain-inspired mechanism for memory organization.
Experiments on LongMemEval, 2WikiMultiHopQA, and MuSiQue show that \textsc{Nomi-Mem} achieves the best R@5 on all three benchmarks and the best average QA performance with GPT-4.1-mini.
Ablations with different retrievers show that SA, DR, and the sparse--dense interaction modules each contribute to performance, supporting self-organization as a practical mechanism for memory retrieval.
\end{abstract}

\section{Introduction}

Large language model (LLM) agents increasingly operate over long-horizon interactions, where useful information accumulates across conversations, tasks, and temporally distant experiences \citep{lewis2020retrieval,izacard2021unsupervised}.
However, effective memory retrieval remains challenging because the information needed to answer a query rarely has a simple surface-level match \citep{longmemeval2024,song2025survey}.
In long-term conversational memory, useful evidence may be scattered across temporally distant interactions, expressed in different surface forms, and informative only when multiple related memories are combined \citep{tulving2002episodic}.
Memory therefore depends not only on storage but also on self-organization: associative cues index relevant memory regions, and the retrieved evidence in turn refines the associative index.

Existing memory systems have explored different strategies for retrieval.
Methods such as Mem0 \citep{chhikara2025mem0} and EverMemOS \citep{hu2026evermemos} introduce factual updating and hierarchical organization, but memory organization and fine-grained evidence retrieval remain only loosely coupled.
Graph-based retrieval methods, such as HippoRAG, introduce knowledge graphs for associative retrieval, but graph traversal often provides only coarse-grained evidence \citep{edge2024local,hipporag-v12025}.
As memory grows, graph updating and maintenance also introduce substantial overhead \citep{wu2026sag}.
While hierarchical methods capture broader contextual information \citep{sarthi2024raptor,zhao2024longrag}, they may dilute fine-grained evidence, especially when answers depend on local cues distributed across multiple dialogue episodes.
LLM-augmented approaches, such as ThinkQE, PBR, and ComoRAG, use query expansion \citep{thinkqe2025,pbr2026} or iterative refinement \citep{comrag2026} to bridge the query--evidence gap, but they typically require multiple inference rounds and additional tokens.
Taken together, existing systems consider both associative indexing and fine-grained retrieval, but lack a self-organization mechanism through which the two mutually shape memory storage and access.


\begin{figure*}[ht]
    \centering
    \includegraphics[width=0.99\textwidth]{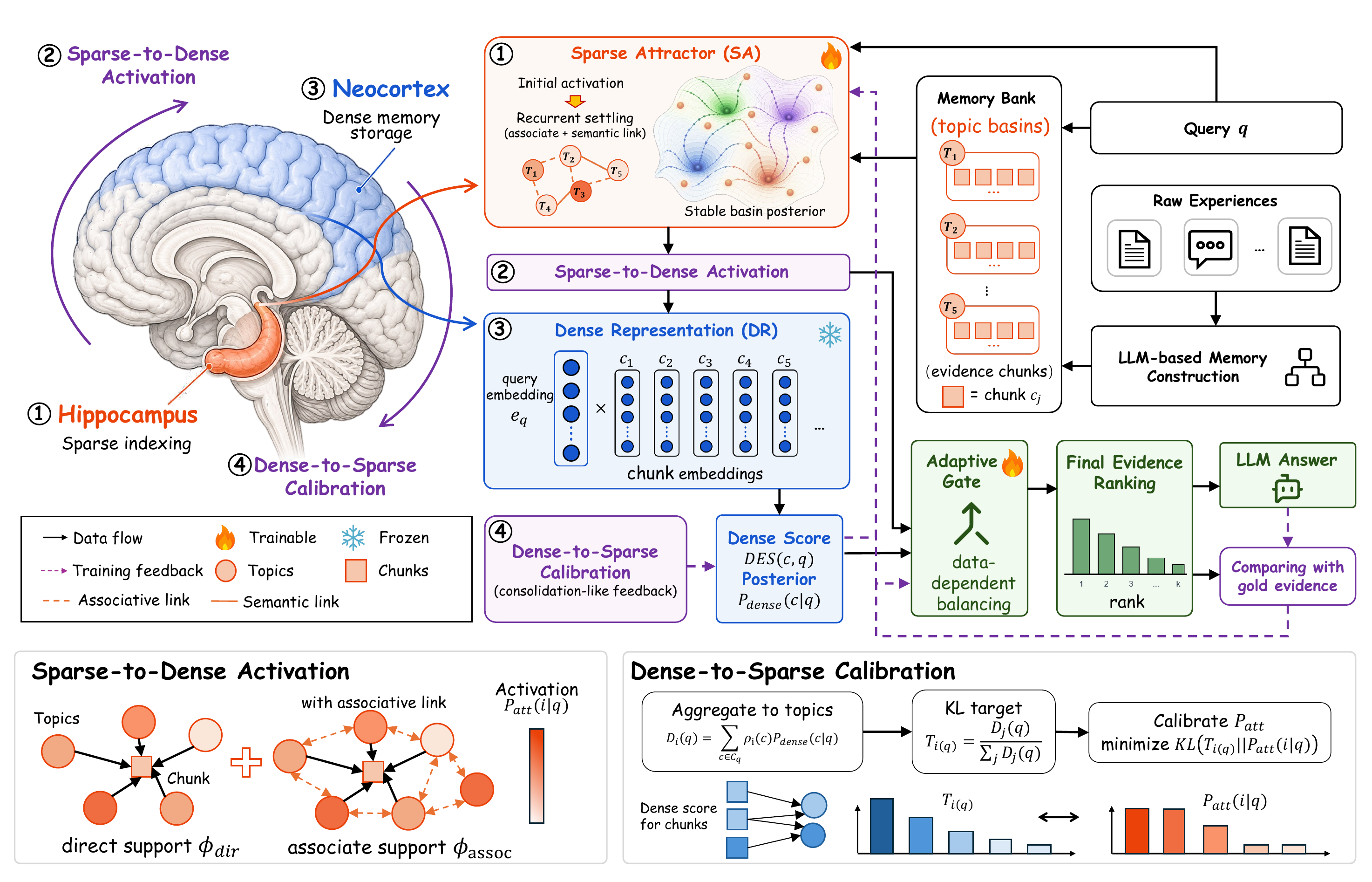}
    \caption{\textbf{Overview of the \textsc{Nomi-Mem} framework.}
    Inspired by hippocampus--neocortex interactions, \textsc{Nomi-Mem} forms a sparse--dense memory organization. The Sparse Attractor (SA) indexes relevant topic basins, sparse-to-dense activation maps topic-level activations to chunk-level retrieval signals, and the Dense Representation module (DR) scores candidate chunks within the activated context. Dense-to-sparse calibration further aligns the SA posterior with dense evidence feedback during training, while an adaptive gate combines sparse and dense signals for final retrieval.}
    \label{fig:framework}
\end{figure*}

In contrast, human memory systems exhibit continuous self-organization, largely relying on the interactions between the hippocampus and the neocortex. The hippocampus provides fast, sparse indexing of cortical representations \citep{scoville1957loss,teyler2007hippocampal}, whereas the neocortex stores fine-grained memories \citep{mcclelland1995there}.
During retrieval, the hippocampus activates distributed cortical representations within relevant memory regions, and cortical recognition signals can in turn modulate hippocampal dynamics to support memory updating \citep{preston2013interplay}.
This bidirectional sparse--dense interaction forms a core mechanism of memory self-organization, offering a concrete algorithmic principle for artificial memory.

Inspired by hippocampus--neocortex interactions in human memory, we propose \textsc{Nomi-Mem}, a sparse--dense memory self-organization framework for LLM agents.
As shown in Figure~\ref{fig:framework}, \textsc{Nomi-Mem} organizes raw dialogue turns into sparse topic-level memory traces and merges related traces into topic basins.
Given a query, the Sparse Attractor (SA), a hippocampal-style network, propagates activation over the topic basins to index relevant memory regions, yielding a topic posterior.
This posterior is projected to the chunk level to expand the candidate set.
Dense Representation (DR) then performs fine-grained memory consolidation via embedding similarity over the candidate chunks, while an adaptive gate learns to balance SA signals with DR scores for final retrieval.
During training, topic-level DR feedback calibrates SA, where it helps SA choose the right topics, closing the sparse--dense interaction loop.


\begin{samepage}
In summary, our contributions are threefold:
\begin{itemize}



\item We propose \textsc{Nomi-Mem}, which translates the self-organizing principles of the human hippocampal--cortical memory system into a brain-inspired framework.
\item We introduce a bidirectional sparse--dense interaction mechanism that aligns sparse memory activation with dense evidence recognition.
\item We achieve the best QA performance on 2WikiMultiHopQA and MuSiQue, improving average QA F1 by 11.7\% over the strongest baseline. Particularly in long-term memory retrieval, \textsc{Nomi-Mem} achieves relative gains of 8.7\% in N@5 on LongMemEval.
\end{itemize}
\end{samepage}

\section{Related Work}

Existing work on memory for LLM agents spans both memory organization and memory access.
Memory systems such as Mem0, A-Mem, and MemoryOS maintain compact, evolving memories through
LLM-augmented extraction and updating \citep{chhikara2025mem0,kang2025memory,xu2026mem}, while EverMemOS
further organizes episodic traces into higher-level memory structures.
Memory-R1 learns memory-management policies through reinforcement learning \citep{yan2026memory},
and HeLa-Mem models associative memory through a dynamic Hebbian graph \citep{zhu2026hela}.
These methods improve how experiences are stored and organized, but memory organization and
fine-grained evidence retrieval remain only loosely coupled.

A complementary line of work focuses on retrieving stored evidence.
Similarity-based retrievers such as BM25 and Contriever rank chunks by lexical or embedding
similarity \citep{robertson1994some,izacard2021unsupervised,ding2025retrieval}.
Structure-augmented methods range from GraphRAG and RAPTOR
\citep{edge2024local,sarthi2024raptor} to recent hypergraph formulations such as HGRAG,
HyperGraphRAG, and HyperRAG \citep{feng2025hyper,wang2026cross,luo2026hypergraphrag},
although graph noise and maintenance can limit scalability.
Query- and feedback-enhanced methods, including ThinkQE and PBR, improve retrieval through
query expansion, personalization, or iterative refinement
\citep{thinkqe2025,rmm2025,pbr2026}, while Self-RAG allows the model itself to decide when to
retrieve or reflect \citep{asai2024self}.
Recent work has also explored biologically or cognitively inspired memory
\citep{fountas2025human,liao2025ecphoryrag}.
HippoRAG uses hippocampal indexing theory with knowledge graphs and Personalized PageRank,
while HippoRAG-v2 extends this view toward non-parametric continual memory
\citep{hipporag-v12025,hipporag-v22025}.
Panini structures experiences at write time into a network of question--answer pairs and retrieves inference chains instead of chunks \citep{rajesh2026panini}, whereas \textsc{Nomi-Mem} keeps evidence chunks and focuses on how sparse topic memory and dense retrieval interact at read time.
MemoRAG uses a dual-system memory to generate retrieval clues, whereas ComoRAG employs a
dynamic memory workspace for iterative evidence refinement
\citep{qian2025memorag,comrag2026}. Overall, these RAG methods primarily focus on improving memory retrieval, whereas memory self-organization remains less explicitly modeled.
In contrast, \textsc{Nomi-Mem} uses SA, inspired by how hippocampal activity settles into stable patterns, to adapt memory activation to each query. It also introduces a bidirectional sparse--dense interaction, in which SA's topic activation guides chunk retrieval and, during training, chunk scores refine SA's topic selection.

\section{Problem Statement}
\label{sec:problem}

Our objective is to develop a memory architecture that supports retrieval across conversations with personal AI assistants.
Let $\mathcal{D}=\{d_1,\ldots,d_S\}$ be a corpus of episodic documents, such as personal conversation sessions or knowledge articles.
A memory bank $\mathcal{M}=\{m_1,\ldots,m_K\}$ is constructed from $\mathcal{D}$. 
For personalized-memory data, each user has an independent memory bank, and a query accesses only its associated user's bank.
Each memory unit $m_i=\{\mathrm{summary}_i,e_i,\mathcal{C}_i,\mathrm{conf}_i\}$ represents a semantically coherent topic with a summary, an embedding $e_i$, a set of evidence chunks $\mathcal{C}_i$, and a confidence score $\mathrm{conf}_i\in[0,1]$ indicating how confidently the summary is supported by $\mathcal{C}_i$.
The full candidate chunk pool is defined as
$
\mathcal{C}=\bigcup_{i=1}^{K}\mathcal{C}_i
$; each chunk can be attributed to multiple source topics.

Given a query $q$, let $\mathcal{G}_q \subseteq \mathcal{C}$ denote the set of gold evidence chunks for $q$.
Each LLM-extracted chunk records the IDs of the source units it comes from, such as dialogue turns or passages. A chunk belongs to $\mathcal{G}_q$ if any of its source units is labeled as gold for $q$.
The retrieval task is to return a ranked list $\pi_q=(c_1,c_2,\ldots)$ over $\mathcal{C}$ such that chunks in $\mathcal{G}_q$ appear at high ranks. 
We evaluate retrieval performance using $\mathrm{Recall}@k$ ($\mathrm{R}@k$) and $\mathrm{NDCG}@k$ ($\mathrm{N}@k$), and further assess LLM answer-generation quality using Exact Match (EM) and token-level F1 scores.

\section{Nomi-Mem Framework}
\label{sec:framework}

\subsection{Memory Bank Construction}

Raw sessions $\mathcal{D}$ are converted into structured memory units through an LLM-based module as a preprocessing step before training.
For each session, the LLM receives the raw episodic document and extracts topics of the form $m_i$ introduced in Section~\ref{sec:problem}, where the embedding $e_i$ is obtained by encoding the topic summary into the shared embedding space.
For each new topic, embedding similarity retrieves a shortlist of existing memory units. A second LLM call then decides whether to add a new unit or merge the topic into one shortlisted unit. Merging appends the new evidence and updates the summary while preserving corrections and temporal changes.

\subsection{Sparse Attractor Dynamics}
\label{subsec:sparse_attractor}
Here, Sparse Attractor (SA) denotes query-conditioned recurrent settling toward a stable topic posterior.
SA maps the query to an initial distribution over topic basins, providing the cue for associative retrieval. For a query embedding $e_q\in\mathbb{R}^{d}$, let $\ell_i^0=e_q^\top e_i/\sqrt{d}$ be the cue logit for basin $i$, let $\boldsymbol\ell^0=(\ell_i^0)_{i=1}^{K}$, and initialize $\mathbf p^0=\operatorname{softmax}(\boldsymbol\ell^0/\tau_{\mathrm{topic}})$, where $\tau_{\mathrm{topic}}>0$ is the topic temperature.

To provide fixed pathways for propagation, SA builds a semantic graph from positive inter-basin embedding similarities and an associative graph from shared episodic metadata (e.g., temporal and event links). Both graphs are then symmetrized and normalized by node degree. We denote the resulting adjacency matrices by $\widetilde{\mathbf W}_{\mathrm{sem}}$ and $\widetilde{\mathbf W}_{\mathrm{assoc}}$.

To adapt these pathways to each query, a shared basin-conditioned adapter $f_\phi$ maps $\mathbf z_i(q)=[\ell_i^0,d_i^{\mathrm{graph}},\mathrm{conf}_i,\sigma(\ell_i^0)]^\top$ to four controls. Here, $d_i^{\mathrm{graph}}$ measures connectivity in the fixed graph, $\mathrm{conf}_i$ records how confidently the basin summary is supported by its evidence chunks, and $\sigma$ is the sigmoid. The four controls are reliability $r_i(q)$, semantic gain $g_i^{\mathrm{sem}}(q)$, associative gain $g_i^{\mathrm{assoc}}(q)$, and activation threshold $\theta_i(q)$. Together, they determine how strongly a basin participates in propagation and how readily it is activated. We define the effective bilateral gains $g_{i,\mathrm{eff}}^{\bullet}(q)=r_i(q)g_i^{\bullet}(q)$ for $\bullet\in\{\mathrm{sem},\mathrm{assoc}\}$ and collect them in $\mathbf g_{\mathrm{eff}}^{\bullet}(q)$.

To make propagation query dependent while retaining symmetry, SA applies the controls to both endpoints and forms the excitation matrix
\begin{equation}
\begin{gathered}
\mathbf B(q)=\eta_{\mathrm{sem}}
\operatorname{Diag}(\mathbf g_{\mathrm{eff}}^{\mathrm{sem}}(q))
\widetilde{\mathbf W}_{\mathrm{sem}}
\operatorname{Diag}(\mathbf g_{\mathrm{eff}}^{\mathrm{sem}}(q))\\
{}+\eta_{\mathrm{assoc}}
\operatorname{Diag}(\mathbf g_{\mathrm{eff}}^{\mathrm{assoc}}(q))
\widetilde{\mathbf W}_{\mathrm{assoc}}
\operatorname{Diag}(\mathbf g_{\mathrm{eff}}^{\mathrm{assoc}}(q)),
\end{gathered}
\label{eq:sa_symmetric_excitation}
\end{equation}
where $\eta_{\mathrm{sem}},\eta_{\mathrm{assoc}}\geq0$ are base interaction strengths. Bilateral control preserves $\mathbf B(q)=\mathbf B(q)^\top$.

To combine graph propagation with query evidence, let $\mathbf A(q)=\mathbf B(q)-\kappa_0(q)\mathbf I$ and $\mathbf b(q)=\beta\boldsymbol\ell^0-\boldsymbol\theta(q)$, where $\boldsymbol\theta(q)=(\theta_i(q))_{i=1}^{K}$ and $\beta$ weights the residual query cue. The adaptive inhibition is $\kappa_0(q)=1.05\max\{\lambda_{\max}(\mathbf B(q)),0\}+10^{-6}$, where $\lambda_{\max}$ is the largest eigenvalue. Starting from $\mathbf p^0$, SA applies
\begin{equation}
\mathbf p^{t+1}=(1-\lambda)\mathbf p^t+
\lambda\operatorname{softmax}\!\left(
\frac{\mathbf A(q)\mathbf p^t+\mathbf b(q)}{\tau_{\mathrm{topic}}}
\right),
\label{eq:sa_damped_update}
\end{equation}
where $\lambda\in(0,1]$ is the damping coefficient. After $T$ updates, SA outputs $P_{\mathrm{att}}(i\mid q)=p_i^T$.

The stationary points of the entropy-regularized energy on the simplex interior coincide with the update's fixed points:
\begin{equation}
\mathcal E_q(\mathbf p)=
-\frac{1}{2}\mathbf p^\top\mathbf A(q)\mathbf p
-\mathbf b(q)^\top\mathbf p
+\tau_{\mathrm{topic}}\sum_i p_i\log p_i,
\qquad \mathbf p\in\Delta^{K-1}.
\label{eq:sa_energy}
\end{equation}
For each query, the chosen $\kappa_0(q)>\lambda_{\max}(\mathbf B(q))$ makes $\mathbf A(q)$ negative definite. The energy is therefore strictly convex and the equilibrium is unique.

\subsection{Dense Representation}

The DR module provides a fine-grained scorer over individual evidence chunks.
For a chunk embedding $h_c\in\mathbb{R}^{d}$, DR uses an alignment matrix $\mathbf R\in\mathbb{R}^{d\times d}$ to compute $\operatorname{DR}_{\mathrm{raw}}(c,q)=e_q^{\top}\mathbf Rh_c/\sqrt{d}$.
$\mathbf R$ is pretrained with a listwise objective that maximizes the posterior mass of gold chunks under $\operatorname{softmax}(\operatorname{DR}_{\mathrm{raw}}/\tau_{\mathrm{pre}})$.
After pretraining, DR is kept fixed during \textsc{Nomi-Mem} training.

All chunk-level scoring is performed over a query-specific candidate set that combines a dense retrieval surface with the chunks attached to SA-activated basins:
\begin{equation}
\mathcal{C}_q
=
\operatorname{TopK}\!\left(\operatorname{DR}_{\mathrm{raw}}(\cdot,q),k_{\mathrm{DR}}\right)
\cup
\bigcup_{i\in\operatorname{TopK}(P_{\mathrm{att}}(\cdot\mid q),k_{\mathrm{basin}})}
\mathcal{C}_i .
\label{eq:candidate_set}
\end{equation}
In this way, SA finds associative candidates that may not be retrieved by dense similarity alone.

Over the candidate pool, we normalize the raw score and form the corresponding dense posterior as
\begin{equation}
\begin{gathered}
\operatorname{DR}(c,q)
=\operatorname{zscore}_{c\in\mathcal{C}_q}\!\left(\operatorname{DR}_{\mathrm{raw}}(c,q)\right),\\
P_{\mathrm{dense}}(c\mid q)
=\operatorname{softmax}\!\left(\operatorname{DR}(\cdot,q)/\tau_{\mathrm{dense}}\right)_c .
\end{gathered}
\label{eq:dr_normalization}
\end{equation}
Here, $\operatorname{zscore}_{c\in\mathcal C_q}$ denotes standardization across the candidate set to zero mean and unit variance.

\subsection{Sparse-to-Dense Activation}
\label{subsec:sparse_to_dense_activation}
Sparse-to-dense activation converts the topic posterior $P_{\mathrm{att}}(\cdot\mid q)$ into a retrieval signal for each chunk $c\in\mathcal C_q$. Its inputs are the posterior, the chunk's source-basin index set $\operatorname{src}(c)=\{i:c\in\mathcal C_i\}$, and the fixed associative topic graph. A chunk receives direct support from its own activated basins and associative support from neighboring activated basins.

The direct and associative signals are
\begin{align}
\psi_{\mathrm{dir}}(c,q)
&=\log\!\left(\varepsilon+\sum_{i\in\operatorname{src}(c)}P_{\mathrm{att}}(i\mid q)\right), \\
\psi_{\mathrm{assoc}}(c,q)
&=\log\!\left(\varepsilon+\sum_{i\in\operatorname{src}(c)}\sum_{j=1}^{K}
(\mathbf W_{\mathrm{raw},\mathrm{assoc}})_{ij}P_{\mathrm{att}}(j\mid q)\right),
\end{align}
where $\varepsilon>0$ and $\mathbf W_{\mathrm{raw},\mathrm{assoc}}$ is the symmetric associative adjacency before degree normalization.
Let $\boldsymbol\psi(c,q)=[\psi_{\mathrm{dir}}(c,q),\psi_{\mathrm{assoc}}(c,q)]^\top$ collect these signals. Their learned mixture is
\begin{equation}
s^{\mathrm{s2d}}(c,q)
=\operatorname{zscore}_{c\in\mathcal{C}_q}
\left(\mathbf{w}^{\top}\boldsymbol\psi(c,q)\right).
\label{eq:s2d_activation_score}
\end{equation}
Here, $\mathbf{w}=\operatorname{softmax}(\mathbf{w}^{\mathrm{raw}})$ gives non-negative mixture weights, and $s^{\mathrm{s2d}}(c,q)$ is the normalized sparse support passed to adaptive fusion.

\subsection{Dense-to-Sparse Calibration and Adaptive Fusion}
\label{subsec:dense_sparse_calibration_fusion}

The previous two modules move information in distinct directions.
SA produces a topic-level posterior $P_{\mathrm{att}}(i\mid q)$ and a chunk-level sparse-to-dense activation $s^{\mathrm{s2d}}(c,q)$, while DR produces a chunk-level evidence posterior $P_{\mathrm{dense}}(c\mid q)$.
This subsection closes the loop: dense evidence is aggregated back to topics to calibrate the attractor, and the calibrated sparse-to-dense activation is then adaptively fused with scores from DR.

\paragraph{Dense evidence as topic feedback.}
The dense posterior is aggregated from chunks back to topics as
\begin{equation}
D_i(q)
=
\sum_{c\in\mathcal{C}_q}
\rho_i(c)P_{\mathrm{dense}}(c\mid q),
\label{eq:dense_topic_aggregation}
\end{equation}
where
$\rho_i(c)=\mathbb{I}[i\in\operatorname{src}(c)]/
(\sum_{j=1}^{K}\mathbb{I}[j\in\operatorname{src}(c)]+\varepsilon)$
redistributes each chunk's dense score equally across its source basins.
Thus, $D_i(q)$ gives the dense support assigned to each topic basin.

\begin{algorithm}[t]
\caption{Nomi-Mem Inference}
\label{alg:epirag_inference}
\begin{algorithmic}[1]
\Require Query $q$; memory bank $\mathcal{M}=\{m_i\}_{i=1}^{K}$ with $e_i$ and $\mathcal{C}_i$; topic graph; trained shared adapter $f_\phi$; pretrained fixed DR module; gate MLP
\Ensure Ranked evidence chunks

\State Initialize $\mathbf p^0$, compute the adapter controls, construct $\mathbf B(q)$ using Eq.~\ref{eq:sa_symmetric_excitation}, and run Eq.~\ref{eq:sa_damped_update} for $T$ steps to obtain $P_{\mathrm{att}}(i\mid q)=p_i^T$
\State $\mathcal{C}_q
\gets
\operatorname{TopK}\!\left(\operatorname{DR}_{\mathrm{raw}}(\cdot,q),k_{\mathrm{DR}}\right)
\cup
\bigcup_{i\in\operatorname{TopK}(P_{\mathrm{att}}(\cdot\mid q),k_{\mathrm{basin}})}\mathcal{C}_i$
\State Compute $\operatorname{DR}(c,q)$ for all $c\in\mathcal{C}_q$ using Eq.~\ref{eq:dr_normalization}

\For{each chunk $c\in\mathcal{C}_q$}
    \State Compute $s^{\mathrm{s2d}}(c,q)$ using Eq.~\ref{eq:s2d_activation_score}
    \State Compute $\operatorname{Gate}(\mathbf f_{qc})$ and $\operatorname{score}(c\mid q)$ using Eq.~\ref{eq:adaptive_fusion}
\EndFor

\State \Return chunks in $\mathcal{C}_q$ sorted by $\operatorname{score}(c\mid q)$ in descending order
\end{algorithmic}
\end{algorithm}

\paragraph{Attractor calibration.}
When gold evidence is available during training, we define the topic-level supervision signal as $G_i(q)=\mathbb{I}[\exists\,c\in\mathcal{G}_q\ \mathrm{s.t.}\ i\in\operatorname{src}(c)]$.
The calibration target combines a normalized gold-topic signal with dense feedback:
\begin{equation}
\begin{gathered}
\widehat P_{\mathrm{cal}}(i\mid q)
=
\alpha
\frac{G_i(q)}
{\sum_{j=1}^{K}G_j(q)+\varepsilon}
+
(1-\alpha)D_i(q),\\
P_{\mathrm{cal}}(\cdot\mid q)=\operatorname{Norm}\!\left(\widehat P_{\mathrm{cal}}(\cdot\mid q)\right).
\end{gathered}
\label{eq:mixed_calibration_target_raw}
\end{equation}
Here, $\operatorname{Norm}$ rescales a non-negative vector to unit sum. The mixing coefficient $\alpha\in[0,1]$ balances gold-topic supervision against dense feedback.
Let $P_{\mathrm{cal}}(\cdot\mid q)$ be the resulting calibration-target distribution over topic basins.
The scalar $\gamma(q)\in[0,1]$ weights calibration using dense-score uncertainty, attractor uncertainty, and training query type. Let $s_1^{\mathrm{DR}}$ and $s_5^{\mathrm{DR}}$ be the first- and fifth-highest raw dense scores. We set
$u_{\mathrm{DR}}(q)=\sigma(1-(s_1^{\mathrm{DR}}-s_5^{\mathrm{DR}}))$ and
$u_{\mathrm{att}}(q)=-\sum_{i=1}^{K}P_{\mathrm{att}}(i\mid q)\log P_{\mathrm{att}}(i\mid q)/\log K$.
The training indicator $\chi_{\mathrm{task}}(q)$ equals one for associative or temporal queries and zero otherwise, including when query-type metadata is unavailable. We compute $\gamma(q)=\operatorname{clip}(0.5u_{\mathrm{DR}}(q)+0.3u_{\mathrm{att}}(q)+0.2\chi_{\mathrm{task}}(q),0,1)$.
We train SA with
\begin{equation}
\mathcal{L}_{\mathrm{d2s}}
=
\operatorname{sg}\!\left(\gamma(q)\right)
D_{\mathrm{KL}}
\left(
\operatorname{sg}\!\left(P_{\mathrm{cal}}(\cdot\mid q)\right)
\;\middle\|\;
P_{\mathrm{att}}(\cdot\mid q)
\right).
\label{eq:d2s_kl_loss}
\end{equation}
The stop-gradient operator $\operatorname{sg}(\cdot)$ keeps both $\gamma(q)$ and $P_{\mathrm{cal}}(\cdot\mid q)$ fixed during backpropagation, so calibration updates $P_{\mathrm{att}}(\cdot\mid q)$ only through the KL term.

\paragraph{Adaptive fusion.}
\textsc{Nomi-Mem} combines dense recognition with sparse-to-dense activation through an adaptive non-negative gate.
The gate feature vector is
$\mathbf f_{qc}=[\operatorname{DR}(c,q),u_{\mathrm{att}}(q),
\psi_{\mathrm{dir}}(c,q),\psi_{\mathrm{assoc}}(c,q)]$.
The gate and final evidence score are
\begin{equation}
\begin{gathered}
\operatorname{Gate}(\mathbf f_{qc})=\operatorname{softplus}\!\left(\operatorname{MLP}(\mathbf f_{qc})\right),\\
\operatorname{score}(c\mid q)=\operatorname{DR}(c,q)+\operatorname{Gate}(\mathbf f_{qc})\,s^{\mathrm{s2d}}(c,q).
\end{gathered}
\label{eq:adaptive_fusion}
\end{equation}
The softplus activation keeps the gate non-negative, so it scales the sparse index correction.
Thus, DR remains the base scorer, while sparse memory contributes a learned, query-dependent correction.

\subsection{Training Objective and Retrieval Pipeline}
\label{subsec:training_inference_pipeline}

\textsc{Nomi-Mem} is optimized with a combination of evidence ranking, dense-to-sparse attractor calibration, and gate regularization:
\begin{equation}
\mathcal{L}
=
\mathcal{L}_{\mathrm{rank}}
+
\eta_{\mathrm{d2s}} \mathcal{L}_{\mathrm{d2s}}
+
\eta_{\mathrm{gate}} \mathcal{L}_{\mathrm{gate}} .
\label{eq:training_objective}
\end{equation}
Here, $\eta_{\mathrm{d2s}},\eta_{\mathrm{gate}}\geq0$ are the loss weights for dense-to-sparse calibration and gate regularization, respectively. $\mathcal{L}_{\mathrm{rank}}$ is a listwise evidence-ranking loss, $\mathcal{L}_{\mathrm{d2s}}$ calibrates SA using dense evidence feedback, and $\mathcal{L}_{\mathrm{gate}}$ regularizes the gate magnitude.

Training updates only lightweight parameters in the sparse and fusion components: the shared adapter parameters $\phi$, sparse-to-dense activation weights, and the gate MLP.
The pretrained DR module remains frozen and provides two fixed signals: DR scores for ranking and a stop-gradient dense posterior for calibrating SA.
Algorithm~\ref{alg:epirag_inference} summarizes the inference pass.
During training, we run the same forward pass, aggregate the dense posterior back to topic basins to form the calibration target $P_{\mathrm{cal}}(\cdot\mid q)$, and update the trainable components with the joint loss in Eq.~\ref{eq:training_objective}.

\section{Experiments}
\label{sec:experiments}
\subsection{Experimental Setup}

\paragraph{Datasets.} \textsc{Nomi-Mem} is evaluated on three memory retrieval benchmarks spanning personal-memory QA and multi-hop QA.
\textbf{LongMemEval} \citep{longmemeval2024} focuses on long-term interactions between humans and AI assistants and contains 500 distinct user queries. Each query is paired with timestamped chat histories spanning roughly 40 sessions, with an average context length of 115K tokens.
\textbf{2WikiMultiHopQA} \citep{ho2020constructing} is evaluated on 1,000 sampled questions with 6,120 associated passages.
\textbf{MuSiQue} \citep{trivedi2022musique} is evaluated on 1,000 sampled questions with 11,656 associated passages.


\paragraph{Baselines.}
We compare four groups of baselines.
\textbf{(1) Full-context LLM.}
The LLM agent directly processes the available full context.
\textbf{(2) Direct Retrieval.}
This group includes standard lexical and dense retrievers, including BM25
\citep{robertson1994some}, Contriever \citep{izacard2021unsupervised}, and Stella
\citep{zhang2024jasper}.
\textbf{(3) Enhanced Retrieval.}
BKRAG reranks candidate chunks with BGE \citep{guo2024bkrag}, PBR incorporates user-specific
features into query expansion \citep{pbr2026}, ThinkQE expands queries through iterative LLM
reasoning \citep{thinkqe2025}, and GFM-RAG performs graph-based retrieval \citep{luo2026gfm}.
\textbf{(4) Memory-based Systems.}
HippoRAG-v1 and HippoRAG-v2 organize external knowledge into bio-inspired graphs
\citep{hipporag-v12025,hipporag-v22025}, while ComoRAG uses an iterative memory workspace to
retrieve and consolidate evidence \citep{comrag2026}.
For end-to-end QA, we include Mem0 \citep{chhikara2025mem0}, EverMemOS \citep{hu2026evermemos}, and HeLa-Mem \citep{zhu2026hela} as recent long-term memory baselines.

\paragraph{Implementation Details.}
All methods use GPT-4.1-mini for answer generation; auxiliary LLM components use GPT-4o-mini with temperature $0$.
Enhanced-retrieval and memory-based retrieval methods use Contriever as the retriever.
We use a query-level 80\%/20\% train--test split, and all methods share the same test queries, corpus, and metrics.
BKRAG, GFM-RAG, and \textsc{Nomi-Mem} are training-based, so all three are trained on the same split. The remaining baselines are training-free and are run in their original settings.
Ablations share the full model's candidate pool, while baselines build their own candidates.
DR is pretrained and frozen; \textsc{Nomi-Mem} updates only the shared adapter parameters $\phi$, sparse-to-dense weights, and gate MLP.
At test time, $\phi$ remains frozen, and $f_\phi$ generates the four controls for each basin in the test memory bank from $\mathbf{z}_i(q)$ without basin-specific fitting.
We use $T=3$, with $(k_{\mathrm{DR}},k_{\mathrm{basin}})=(60,50)$ for LongMemEval and $(512,256)$ for 2Wiki and MuSiQue.
Reported results are averaged over five runs with different random seeds. For methods requiring training, the seed affects training, retrieval, and answer generation. For training-free methods, it affects retrieval and answer generation, and for deterministic retrieval methods only answer generation.
We use $\lambda=0.7$, $\beta=0.65$, and $\alpha=0.8$ across the three benchmarks.
Experiments were conducted on a single NVIDIA RTX 3090 GPU.

\subsection{Overall Performance}

\begin{table*}[t]
\centering
\begin{threeparttable}
\caption{Retrieval performance across three datasets. Enhanced and memory-based retrieval methods use Contriever as the retriever. The \textbf{best} and \underline{second-best} results are highlighted.}
\label{tab:retrieval_performance}
{\small
\setlength{\tabcolsep}{2pt}
\begin{tabular*}{\textwidth}{@{\extracolsep{\fill}}lcccccccccccc@{}}
\toprule
\multirow{2}{*}{Method}
& \multicolumn{4}{c}{LongMemEval}
& \multicolumn{4}{c}{2Wiki}
& \multicolumn{4}{c}{MuSiQue} \\
\cmidrule(lr){2-5}
\cmidrule(lr){6-9}
\cmidrule(lr){10-13}
& R@3 & R@5 & N@3 & N@5
& R@3 & R@5 & N@3 & N@5
& R@3 & R@5 & N@3 & N@5 \\
\midrule

\multicolumn{13}{@{}l}{{\normalsize\bfseries\itshape Direct Retrieval}} \\
BM25
& 64.08 & 71.50 & 57.03 & 57.18
& 59.75 & 65.25 & 67.36 & 67.89
& 38.83 & 44.96 & 44.16 & 46.46 \\
Contriever
& 75.08 & 79.33 & 64.38 & 63.93
& 52.63 & 56.50 & 57.33 & 57.54
& 40.54 & 47.38 & 46.50 & 49.13 \\
Stella
& 68.17 & 81.75 & 59.02 & 62.77
& 51.88 & 56.25 & 59.77 & 59.83
& 26.54 & 31.92 & 28.54 & 30.83 \\

\midrule
\multicolumn{13}{@{}l}{{\normalsize\bfseries\itshape Enhanced Retrieval}} \\
BKRAG 
& 73.75 & 82.92 & 64.08 & 65.71
& 71.38 & 73.50 & 80.78 & 78.83
& 50.46 & 56.96 & 57.69 & 59.91 \\
PBR
& 76.58 & \underline{86.58} & 66.28 & 68.09
& 53.50 & 57.75 & 57.15 & 58.00
& 41.21 & 48.17 & 44.74 & 47.55 \\
ThinkQE
& 71.58 & 77.67 & 61.02 & 62.67
& 66.00 & 74.25 & 70.99 & 73.24
& 48.67 & 55.88 & 52.00 & 54.93 \\
GFM-RAG
& 75.17 & 83.83 & 63.11 & 65.55
& 73.75 & 80.63 & 80.40 & 81.12
& 42.54 & 46.42 & 45.89 & 46.71 \\

\midrule
\multicolumn{13}{@{}l}{{\normalsize\bfseries\itshape Memory-based Retrieval}} \\
HippoRAG-v1
& 41.75 & 52.17 & 36.94 & 40.23
& 56.75 & 72.00 & 55.48 & 62.22
& 47.83 & 53.13 & 54.59 & 56.01 \\
HippoRAG-v2
& 73.75 & 80.58 & \underline{66.85} & 67.99
& \underline{79.63} & \underline{85.25} & \underline{85.24} & \underline{85.21}
& \textbf{55.38} & \underline{62.63} & \underline{59.82} & \underline{62.31} \\
ComoRAG
& \underline{76.92} & 84.25 & 66.52 & \underline{68.13}
& 57.88 & 65.25 & 63.01 & 64.81
& 45.79 & 52.79 & 50.88 & 53.71 \\
\cmidrule(lr){1-13}
Nomi-Mem (ours)
& \textbf{79.83} & \textbf{90.58} & \textbf{72.31} & \textbf{74.08}
& \textbf{85.88} & \textbf{93.38} & \textbf{92.42} & \textbf{93.18}
& \underline{54.75 } & \textbf{65.54} & \textbf{60.44} & \textbf{63.90} \\

\bottomrule
\end{tabular*}
}
\end{threeparttable}
\end{table*}

Retrieval performance across benchmarks is summarized in Table~\ref{tab:retrieval_performance}.
Among the compared methods, \textsc{Nomi-Mem} ranks first or second across all retrieval metrics and achieves the best R@5 on all three benchmarks.

Although it does not use per-query LLM reflection, it outperforms ComoRAG on all metrics. It also outperforms HippoRAG-v2 on most metrics, with the largest margins on LongMemEval.


We further evaluate answer generation performance using the top-5 retrieved chunks, as shown in Table~\ref{tab:qa_performance}. \textsc{Nomi-Mem} ranks first on seven of the eight QA metrics and second on LongMemEval EM.
On LongMemEval, its QA performance is comparable to that of the strongest baseline.
Its average F1 exceeds that of the strongest baseline, ThinkQE, by 5.32 points, corresponding to an 11.7\% relative gain.
\textsc{Nomi-Mem} also leads on MuSiQue while using fewer inference-time tokens than ThinkQE (1,818.4 vs. 4,010.4), and it outperforms the full-context LLM on all six dataset-level QA metrics.

\begin{table*}[t!]
\centering
\begin{threeparttable}
\caption{QA performance across three datasets. GPT-4.1-mini is used for answer generation.
For retrieval-based methods, the top-5 retrieved evidence chunks are provided as context.
The \textbf{best} and \underline{second-best} results are highlighted.}
\label{tab:qa_performance}
{\small
\setlength{\tabcolsep}{2pt}
\begin{tabular*}{\textwidth}{@{\extracolsep{\fill}}lcccccccc@{}}
\toprule
\multirow{2}{*}{Method}
& \multicolumn{2}{c}{LongMemEval}
& \multicolumn{2}{c}{2Wiki}
& \multicolumn{2}{c}{MuSiQue}
& \multicolumn{2}{c}{Average} \\
\cmidrule(lr){2-3}
\cmidrule(lr){4-5}
\cmidrule(lr){6-7}
\cmidrule(lr){8-9}
& EM & F1 & EM & F1 & EM & F1 & EM & F1 \\
\midrule

\multicolumn{9}{@{}l}{{\normalsize\bfseries\itshape Full-context LLM}} \\

GPT-4.1-mini
& 23.00 & 38.82
& 22.00 & 26.81
& 6.00 & 14.86
& 17.00 & 26.83 \\

\midrule
\multicolumn{9}{@{}l}{{\normalsize\bfseries\itshape Direct Retrieval}} \\

BM25 \citep{robertson1994some}
& 29.00 & 36.55
& 39.50 & 46.11
& 19.00 & 29.56
& 29.17 & 37.41 \\

Contriever \citep{izacard2021unsupervised}
& 30.00 & 38.49
& 37.50 & 44.44
& 19.00 & 27.56
& 28.83 & 36.83 \\

Stella \citep{zhang2024jasper}
& 32.00 & 41.69
& 33.00 & 39.82
& 17.00 & 23.03
& 27.33 & 34.85 \\

\midrule
\multicolumn{9}{@{}l}{{\normalsize\bfseries\itshape Enhanced Retrieval}} \\

BKRAG \citep{guo2024bkrag}
& \textbf{37.00} & \underline{43.36}
& 48.00 & 56.87
& 20.00 & 32.74
& 35.00 & 44.32 \\

PBR \citep{pbr2026}
& 29.00 & 39.98
& 32.00 & 40.01
& 25.50 & 34.72
& 28.83 & 38.24 \\

ThinkQE \citep{thinkqe2025}
& 30.00 & 38.22
& 49.50 & 59.71
& \underline{27.50} & \underline{38.40}
& \underline{35.67} & \underline{45.44} \\

GFM-RAG \citep{luo2026gfm}
& 28.00 & 36.20
& \underline{55.00} & \underline{63.60}
& 19.50 & 27.67
& 34.17 & 42.49 \\


\midrule
\multicolumn{9}{@{}l}{{\normalsize\bfseries\itshape Memory-based Systems}} \\

Mem0 \citep{chhikara2025mem0}
& 27.00 & 35.98
& 38.50 & 45.91
& 18.50 & 28.01
& 28.00 & 36.63 \\

EverMemOS \citep{hu2026evermemos}
& 22.00 & 32.28
& 49.50 & 58.67
& 22.50 & 33.45
& 31.33 & 41.47 \\

HeLa-Mem \citep{zhu2026hela}
& 30.00 & 38.98
& 40.00 & 46.60
& 18.00 & 27.23
& 29.33 & 37.60 \\

HippoRAG-v1 \citep{hipporag-v12025}
& 18.00 & 24.27
& 45.00 & 52.92
& 21.00 & 27.77
& 28.00 & 34.99 \\

HippoRAG-v2 \citep{hipporag-v22025}
& 29.00 & 36.23
& 50.50 & 61.34
& 27.00 & 38.20
& 35.50 & 45.26 \\

ComoRAG \citep{comrag2026}
& 30.00 & 38.34
& 43.00 & 51.01
& 21.50 & 32.06
& 31.50 & 40.47 \\

\cmidrule(lr){1-9}

Nomi-Mem (ours)
& \underline{36.00} & \textbf{43.61}
& \textbf{60.00} & \textbf{69.62}
& \textbf{29.00} & \textbf{39.04}
& \textbf{41.67} & \textbf{50.76} \\

\bottomrule
\end{tabular*}
}
\end{threeparttable}
\end{table*}

\subsection{Ablation Study}
\label{sec:ablation}


\paragraph{Complementary Memory Sources.}
As shown in Table~\ref{tab:ablation_components}, both SA and DR contribute to the final retrieval performance, serving as complementary memory sources.
Notably, removing SA leads to a substantial performance drop, with declines exceeding 10\% on the multi-hop QA datasets.



\begin{figure*}[ht!]
\centering
\includegraphics[width=1\textwidth]{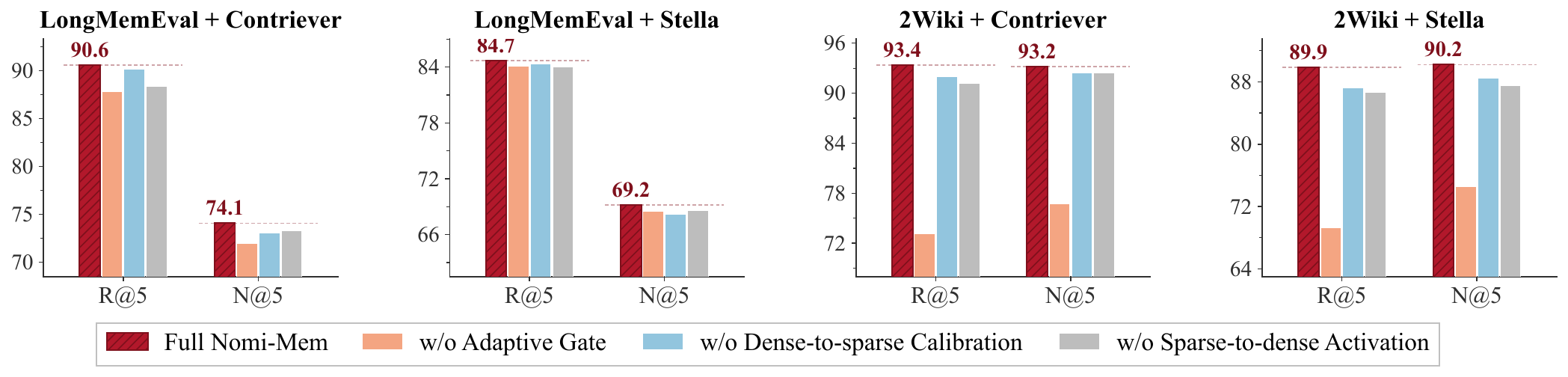}
\caption{Ablation study of sparse--dense mechanisms with both memory backbones retained. Results are reported on LongMemEval and 2Wiki with two retrievers. w/o Adaptive Gate replaces the learned gate with a single learned weight shared by all queries and chunks.}
\label{fig:ablation_longmemeval_2wiki}
\end{figure*}

\paragraph{Sparse--Dense Interaction.}
With both SA and DR retained, Figure~\ref{fig:ablation_longmemeval_2wiki} examines three components of sparse--dense interaction: sparse-to-dense activation $s^{\mathrm{s2d}}(c,q)$, the adaptive gate $\operatorname{Gate}(\mathbf f_{qc})$, and dense-to-sparse calibration.
Removing the adaptive gate disables dynamic cortical--hippocampal gain control and reduces R@5 on 2Wiki by more than 20 percentage points for both retrievers.
Removing dense-to-sparse calibration eliminates the topic-level signal used to train SA, which combines gold-topic labels and DR feedback.
Removing sparse-to-dense activation replaces the learned sparse-to-dense score with a fixed graph-derived score, while graph evidence still enters through the gate. Overall, all three mechanisms contribute to the retrieval performance of \textsc{Nomi-Mem}.

\begin{table}[ht!]
\centering
\begin{threeparttable}
\caption{Ablation study of \textsc{Nomi-Mem} components across datasets and retrievers. Full denotes the complete model; w/o SA removes the sparse topic memory and ranks by DR alone; w/o DR replaces the pretrained DR score with the retriever's cosine similarity during both training and inference. Best results within each dataset--retriever group are highlighted in bold.}
\label{tab:ablation_components}
{\small
\setlength{\tabcolsep}{1pt}
\begin{tabular*}{\columnwidth}{@{\extracolsep{\fill}}ccccccc@{}}
\toprule
\multirow{2}{*}{Dataset}
& \multicolumn{2}{c}{Full}
& \multicolumn{2}{c}{w/o SA}
& \multicolumn{2}{c}{w/o DR} \\
\cmidrule(lr){2-3}
\cmidrule(lr){4-5}
\cmidrule(lr){6-7}
& R@5 & N@5 & R@5 & N@5 & R@5 & N@5 \\
\midrule

\multicolumn{7}{c}{\textit{Contriever}} \\
LongMemEval
& \textbf{90.58} & \textbf{74.08}
& 86.42 & 70.37
& 87.75 & 69.37 \\
2Wiki
& \textbf{93.38} & \textbf{93.18}
& 69.38 & 71.71
& 92.38 & 92.07 \\
MuSiQue
& \textbf{65.54} & \textbf{63.90}
& 51.96 & 54.58
& 60.75 & 60.83 \\
\midrule

\multicolumn{7}{c}{\textit{Stella}} \\
LongMemEval
& \textbf{84.70} & \textbf{69.20}
& 82.75 & 66.84
& 82.33 & 64.74 \\
2Wiki
& \textbf{89.90} & 90.20
& 65.75 & 71.13
& 89.88 & \textbf{90.21} \\
MuSiQue
& \textbf{64.00} & \textbf{65.90}
& 43.92 & 43.93
& 60.79 & 62.24 \\

\bottomrule
\end{tabular*}
}
\end{threeparttable}
\end{table}

\subsection{Visualization Case Study}

\begin{figure}[H]
\centering
\begin{minipage}[t]{0.46\textwidth}
    \vspace{0pt}
    \centering
    \includegraphics[width=0.94\linewidth]{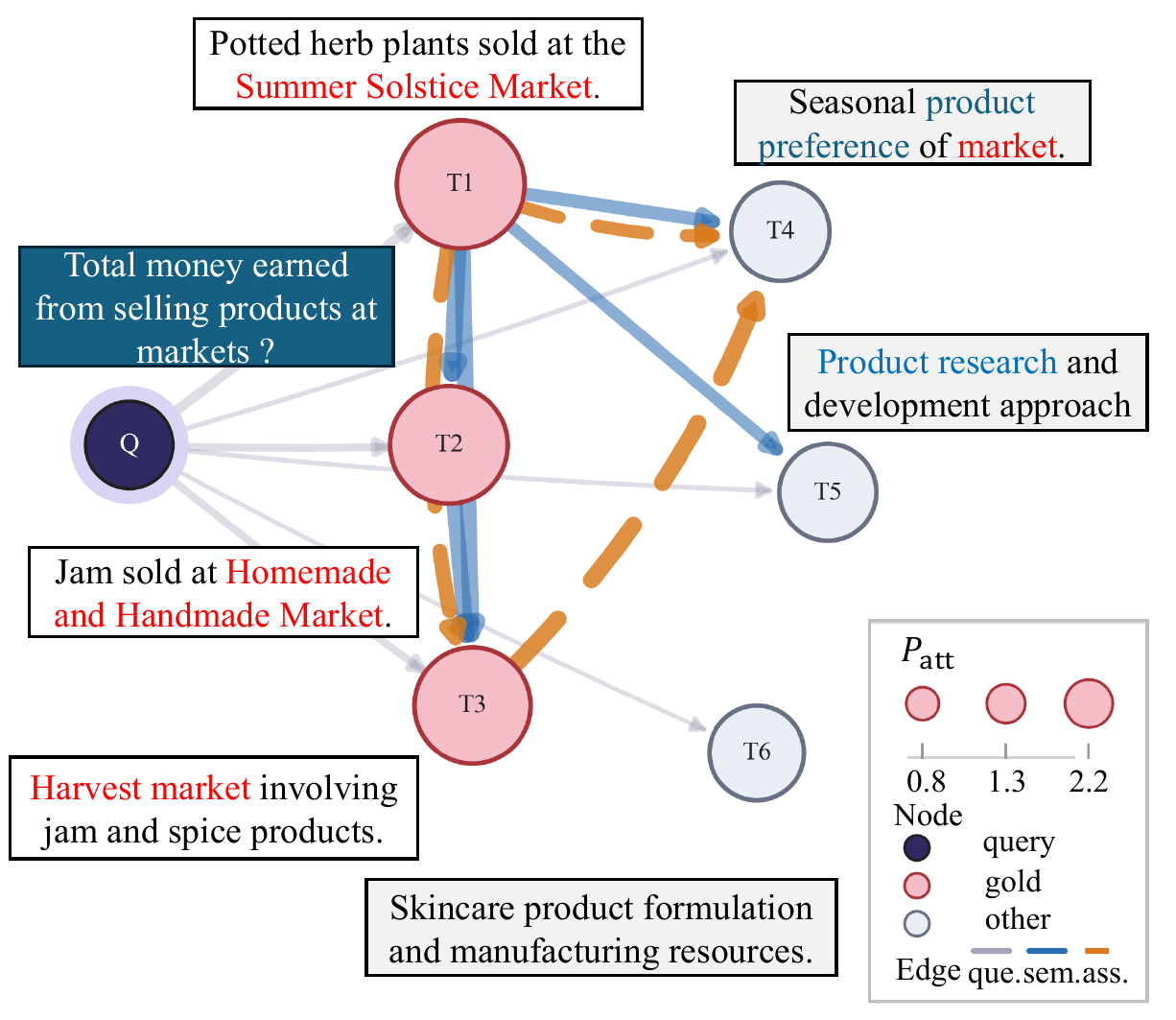}
    \captionof{figure}{Case illustration of topic activation. Node size indicates the attractor-based topic posterior, and edges encode semantic and associative links.}
    \label{fig:attractor1}
\end{minipage}
\hfill
\begin{minipage}[t]{0.49\textwidth}
    \vspace{0pt}
    \centering
    \includegraphics[width=0.94\linewidth]{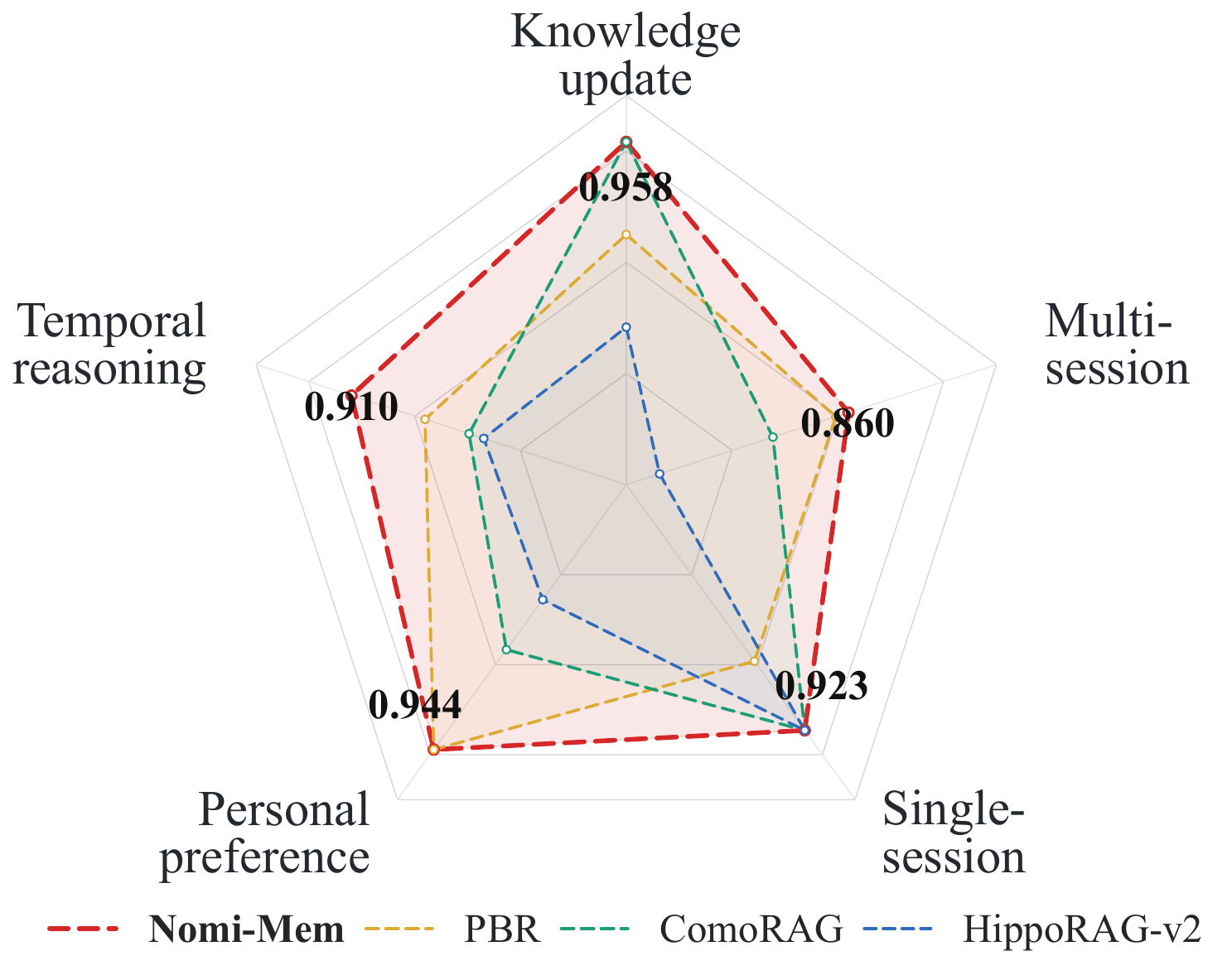}
    \captionof{figure}{R@5 across LongMemEval question types, including single-session, preference-based, multi-session, temporal reasoning, and knowledge-update questions.}
    \label{fig:question_type}
\end{minipage}
\end{figure}

Figure~\ref{fig:attractor1} shows the topic activation produced by SA.
Given a query, different topic basins are stimulated and connected through semantic and associative edges. The size of each circle represents the attractor-based topic posterior, with larger circles indicating higher activation. In this case, the question asks about the total money earned from selling products at different markets. Topics T1, T2, T3, T4, and T5 are connected by semantic links because they all contain information related to products and markets. In addition, T1, T3, and T4 are connected by associative links because they encode related personal experiences not captured by lexical overlap. Overall, T1, T2, and T3 receive higher activation scores, suggesting that they provide more useful retrieval cues for answering the query.

\subsection{Analysis by Question Type}
We evaluate the retrieval performance of \textsc{Nomi-Mem} across different LongMemEval question types in Fig.~\ref{fig:question_type}.
{\widowpenalty=10000
\textsc{Nomi-Mem} performs best among the compared methods on temporal reasoning, multi-session reasoning, and knowledge updates. ComoRAG obtains comparable performance on knowledge-update questions but performs worse on multi-session and temporal-reasoning questions. For single-session questions, \textsc{Nomi-Mem}, ComoRAG, and HippoRAG-v2 achieve comparable performance, while PBR shows less stable results.
Overall, these results suggest that sparse--dense coordination enables \textsc{Nomi-Mem} to preserve retrieval accuracy on simpler questions while supporting memory updating and associative reasoning on more complex questions.
\par}

\section{Conclusion}

We propose \textsc{Nomi-Mem}, a sparse--dense memory self-organization framework for LLM agents that addresses memory retrieval when queries require multi-hop associative reasoning.
\textsc{Nomi-Mem} coordinates sparse indexing and dense evidence representation through a bio-inspired interaction: SA indexes topic-level memory regions, while DR identifies fine-grained evidence within these regions.
Experiments on LongMemEval, 2WikiMultiHopQA, and MuSiQue show consistently strong retrieval and answer-generation performance and indicate that each sparse--dense interaction module contributes to the final results.
Despite these results, several limitations remain: evaluation is limited to text-based QA benchmarks, and the main experiments construct memory banks offline. 
Future work should validate \textsc{Nomi-Mem} in broader, continuously updated assistant settings and extend it with online memory-bank maintenance and adaptive candidate budgeting to improve deployment robustness.

\begingroup
\fontsize{8.5pt}{9.25pt}\selectfont
\setlength{\bibsep}{1pt plus 0.2ex}
\bibliographystyle{unsrtnat}
\bibliography{nomi_mem_references}
\endgroup

\end{document}